\documentclass{esannV2}
\usepackage{graphicx}
\usepackage[utf8]{inputenc}
\usepackage{amssymb,amsmath,amsthm,array,booktabs}
\newtheorem{proposition}{Proposition}
\title{Geometry-Screened Refit-Aware Compression of ReLU Networks}
\author{Ravi Dhiman\\
\vspace{.3cm}\\
IMT School for Advanced Studies Lucca\\
Lucca, Italy}
\begin{document}
\maketitle
\begin{abstract}
Width reduction of pretrained ReLU networks can remove functionally important activation boundaries, while repeated reconstruction makes structure-aware compression expensive. We propose geometry-screened refit-aware merging: same-sign neurons are replaced by synthesized ReLU boundaries, candidates are shortlisted using activation-disagreement distortion, and merges are chosen through efficient post-refitting scores. A geometry-only variant provides faster compression. We derive exact local distortion and an overlap-dependent bound for simultaneous merges. On 30 synthetic two-dimensional teachers at two width budgets, our main method GSRM attains mean RMSE 0.01603, outperforming five matched baselines including greedy feature selection (0.01757), with comparable measured compression time.
\end{abstract}
\section{Introduction}
Reducing network width without retraining a student model requires deciding which nonlinear features can be removed or combined without destroying the input--output map. Weight-magnitude pruning is inexpensive but ignores functional compensation; forward feature selection explicitly fits retained units, yet cannot create new nonlinear features. Merging offers a middle ground, but a useful method must determine both \emph{which boundaries to combine} and \emph{how much error remains after reconstruction}.

For shallow ReLU networks, each neuron introduces an activation hyperplane. The functional effect of combining two hyperplanes depends on their activation-disagreement region, not merely on weight-vector proximity. We exploit this geometry to propose \emph{geometry-screened refit-aware merging} (GSRM). The procedure constructs one replacement boundary from two same-sign neurons, screens candidate pairs by their exact local merging distortion, and selects among the shortlist by optimal empirical coefficient reconstruction. A lightweight geometry-only variant trades some accuracy for very low selection cost.

Our contributions are: (i) an architecture-realizable boundary-synthesis rule with an exact characterization of local functional distortion; (ii) an overlap-dependent $L^2$ bound for disjoint simultaneous merges, with an explicit distinction between population and calibration refitting; and (iii) a fast, refit-aware selection implementation evaluated against five matched alternatives. Unlike methods that only discard teacher features, GSRM synthesizes new activation hyperplanes. We claim an empirical advantage in the stated shallow synthetic setting, not a guarantee of global optimality.

\paragraph{Related work.}
Compression includes pruning/quantization~\cite{han2016}, data-free distillation~\cite{chen2019}, and structured channel removal~\cite{luo2017,liu2017}. SparseGPT~\cite{frantar2023} and Wanda~\cite{sun2024} focus on weight sparsity. Neuron Merging~\cite{kim2020merging} compensates for removed units; LayerMerge~\cite{kim2024} reduces depth. Model folding~\cite{wang2025}, projection-based folding~\cite{saukh2026}, and inverse-activation merging~\cite{kuniya2026} exploit other forms of redundancy. Unlike calibration-free folding, our approach uses calibration inputs to \emph{synthesize ReLU activation boundaries} and score their post-refit error; no gradient-based training is required.
\section{Architecture-realizable boundary merges}
Consider a shallow ReLU network with scalar output, defined on $\Omega\subset\mathbb R^d$ as
\begin{equation}\label{eq:teacher}
f(x)=a+b^\top x+\sum_{i=1}^{N}c_i\sigma(u_i(x)),\qquad
u_i(x)=w_i^\top x-t_i,
\end{equation}
where $\sigma(z)=\max\{0,z\}$. Our goal is to reduce the number of hidden neurons while approximately preserving the network function. To this end, we consider merging two neurons $i$ and $j$ whose output coefficients have the same sign, i.e., $c_ic_j>0$. Let $s=\operatorname{sign}(c_i)=\operatorname{sign}(c_j)$. We replace their combined contribution with a single ReLU neuron,
\begin{equation}\label{eq:merge}
\widetilde h_{ij}(x)=s\,\sigma\!\left(|c_i|u_i(x)+|c_j|u_j(x)\right).
\end{equation}
The replacement is directly representable within the original architecture, with coefficient $\widetilde c=s(|c_i|+|c_j|)$, weight vector $\widetilde w=(|c_i|w_i+|c_j|w_j)/(|c_i|+|c_j|)$, and offset $\widetilde t=(|c_i|t_i+|c_j|t_j)/(|c_i|+|c_j|)$. Thus, the merge requires no additional optimization to construct and reduces the network width by one neuron, corresponding to $d+2$ fewer parameters in (\ref{eq:teacher}).

\begin{proposition}[Exact local distortion]\label{prop:local}
Put $A_i(x)=|c_i|u_i(x)$ and $A_j(x)=|c_j|u_j(x)$. If $h_{ij}=c_i\sigma(u_i)+c_j\sigma(u_j)$, then
\begin{equation}\label{eq:exact}
 h_{ij}(x)-\widetilde h_{ij}(x)
 =s\,\mathbf 1_{\{A_iA_j<0\}}\min\{|A_i(x)|,|A_j(x)|\}.
\end{equation}
In particular, the perturbation is supported on the activation-disagreement region $D_{ij}=\{x:u_i(x)u_j(x)<0\}$.
\end{proposition}
\noindent\emph{Proof.} Positive homogeneity gives $h_{ij}=s[\sigma(A_i)+\sigma(A_j)]$ and $\widetilde h_{ij}=s\sigma(A_i+A_j)$. For like-signed arguments the difference vanishes. For $A_i>0>A_j$, it equals $s[A_i-\max(0,A_i+A_j)]$, which is $s\min(A_i,|A_j|)$; the other case is symmetric. $\square$

The identity clarifies both the benefit and the limitation of this merge: two units are combined exactly wherever their activation states agree; potentially large errors arise in disagreement regions where both conflicting preactivations have large magnitudes. For an input probability measure $\mu$,
\begin{equation}\label{eq:pairnorm}
\|h_{ij}-\widetilde h_{ij}\|_{L^2(\mu)}^2
=\int_{D_{ij}}\min\{|c_iu_i|,|c_ju_j|\}^2\,d\mu.
\end{equation}

\section{Overlap-dependent structural guarantee}
Select $K$ disjoint, same-sign neuron pairs $\mathcal M=\{p_1,\ldots,p_K\}$, with no neuron in more than one pair. Merge all pairs using (\ref{eq:merge}), while retaining all other units and the original affine part. Let $h_{\mathcal M}$ denote the resulting width-$(N-K)$ network, and let $d_p=f_p-\widetilde f_p$ be the signed discrepancy of pair $p$. Define the overlap multiplicity
\begin{equation}\label{eq:kappa}
\kappa_{\mathcal M}=\operatorname*{ess\,sup}_{x\sim\mu}
\sum_{p\in\mathcal M}\mathbf 1_{D_p}(x).
\end{equation}
\begin{proposition}[Geometry-dependent width-reduction bound]\label{prop:overlap}
For any probability measure $\mu$ supported on $\Omega$,
\begin{equation}\label{eq:bound}
\|f-h_{\mathcal M}\|_{L^2(\mu)}^2\le
\kappa_{\mathcal M}\sum_{p=(i,j)\in\mathcal M}
\int_{D_p}\min\{|c_iu_i|,|c_ju_j|\}^2\,d\mu.
\end{equation}
If $g_{\mathcal M}$ is the exact $L^2(\mu)$ orthogonal projection of $f$ onto the feature span of the merged network (including its affine features), then the same right-hand side also bounds $\|f-g_{\mathcal M}\|_{L^2(\mu)}^2$.
\end{proposition}
\noindent\emph{Proof.} Disjointness of the neuron pairs yields $f-h_{\mathcal M}=\sum_{p\in\mathcal M}d_p$. Almost everywhere at most $\kappa_{\mathcal M}$ terms are nonzero. Pointwise Cauchy--Schwarz gives $|\sum_p d_p|^2\le\kappa_{\mathcal M}\sum_p|d_p|^2$; integrate and use Proposition~\ref{prop:local}. The pre-refit function $h_{\mathcal M}$ lies in the merged feature span. Orthogonal projection minimizes squared $L^2(\mu)$ error over that span and cannot be worse than $h_{\mathcal M}$. $\square$

The bound is constructive: every admissible set $\mathcal M$ defines an actual smaller network. For disjoint disagreement regions $\kappa_{\mathcal M}=1$, the perturbations have disjoint supports and the pre-refit squared error equals the sum of their squared norms. In general $1\le\kappa_{\mathcal M}\le K$ for nontrivial merges, and the guarantee may be loose when many disagreement regions overlap. It is not an approximation ratio relative to an unrestricted width-$(N-K)$ network.

\paragraph{Empirical versus population refitting.}
Let $\widehat\mu$ denote the empirical measure on the calibration inputs. Least-squares refitting is projection in $L^2(\widehat\mu)$, not necessarily in $L^2(\mu)$. Accordingly, Proposition~\ref{prop:overlap} applies to the empirical error if its terms are evaluated under $\widehat\mu$. A bound measured on a separate evaluation grid only certifies the corresponding grid measure; it must not be presented as a continuous-domain certificate for an unseen distribution. This distinction is central to our experiments.

\section{Geometry-screened refit-aware compression}
\begin{figure}[t]
\centering
\includegraphics[width=\linewidth]{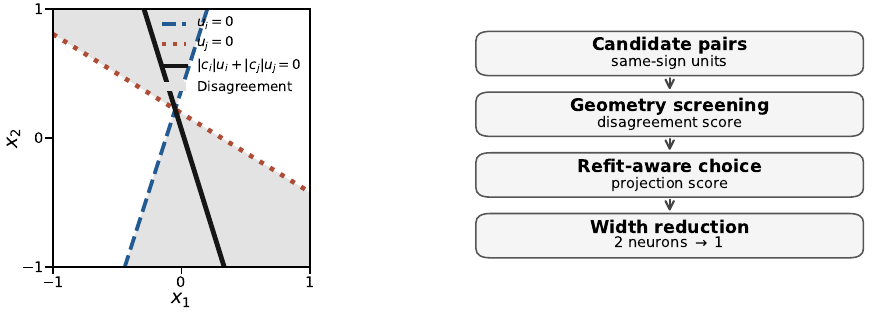}
\vspace{-0.22cm}
\caption{Geometry of a same-sign ReLU merge (left) and the proposed reduction procedure (right). Original activation lines are dashed/dotted; the black line is the synthesized boundary. Shading marks the activation-disagreement region, where the local merge error can be nonzero.}
\label{fig:geometry}
\end{figure}

Starting from the trained teacher, GSRM iteratively reduces the width by one. At every step it (1) enumerates same-sign pairs and computes their empirical local distortion using (\ref{eq:pairnorm}); (2) retains the $q=12$ lowest-cost pairs; (3) constructs each synthesized boundary using (\ref{eq:merge}) and scores its optimal coefficient reconstruction; and (4) applies and refits the lowest-error candidate. The held-out evaluation grid is never used in selection. Its geometry-only counterpart selects $N-r$ disjoint pairs once by the local score, synthesizes their boundaries and refits only once. Thus the variants share the construction but differ in their \emph{selection objective} and reconstruction budget.

For any candidate retained/merged matrix $B$, the empirical refit objective is $E(B)=\min_{\beta}\|y-B\beta\|_2^2=\|(I-P_B)y\|_2^2$, where $P_B=BB^\dagger$. For multiple proposed replacements $\phi$ sharing retained features $B$, with $v=(I-P_B)\phi$ and $r_B=(I-P_B)y$, exact candidate scoring satisfies
\begin{equation}\label{eq:projection}
\min_{\beta,\gamma}\|y-B\beta-\gamma\phi\|_2^2
=\|r_B\|_2^2-\frac{\langle r_B,v\rangle^2}{\|v\|_2^2},
\end{equation}
where the quotient vanishes for $v=0$. This is a standard projection identity. Our optimized implementation evaluates candidate replacements via a single shared normal-equation factorization of the current feature matrix, using the exact leave-two-out-and-in identity, with direct least-squares fallback for ill-conditioned systems. The selected candidate is subsequently refitted by stable least squares.
The output width decreases by exactly one per operation. The geometry-based shortlist is heuristic and has no approximation ratio relative to all width-$r$ students.

\section{Experiments}
\paragraph{Controlled protocol and baselines.}
We evaluate width reduction of scalar-output, two-dimensional ReLU teachers ($N=30$) on $[-1,1]^2$. The three families have positive, independently signed, or approximately paired opposite-sign coefficients. Teacher directions are unit-normalized, offsets are sampled in $[-0.7,0.7]$, and coefficient magnitudes in $[0.25,1.4]$. 10 seeds per family and target widths $r\in\{20,24\}$ give 60 matched teacher--budget settings. Each method uses the same 400 uniformly sampled calibration inputs, teacher function and independent $61\times61$ uniform evaluation grid. We report grid RMSE, not population error. The six methods are: random teacher-feature subset (RS), top-$|c_i|$ subset (Mag), random same-sign matching (RM), geometry-only matching (Geo), greedy forward teacher-feature selection with coefficient refitting (Greedy), and the proposed GSRM. All methods refit output and affine coefficients on identical calibration data; only GSRM and the matching methods synthesize new boundaries. Final widths and parameter budgets are identical. Random baselines use fixed independent random seeds.

\begin{table}[t]
\centering\small
\caption{Mean evaluation-grid RMSE on 60 matched teacher--budget instances. All yield $4r+3$ parameters from $123$ teacher parameters. Lower is better.}
\label{tab:all}
\begin{tabular}{lrr}
\toprule
Method & Mean RMSE $\downarrow$ & Median RMSE $\downarrow$\\
\midrule
Random subset (RS) & .04390 & .03536\\
Magnitude subset (Mag) & .02205 & .01971\\
Random matching (RM) & .06519 & .06394\\
Geometry-only (Geo) & .02479 & .02009\\
Teacher greedy (Greedy) & .01757 & .01637\\
\textbf{GSRM (proposed)} & \textbf{.01603} & \textbf{.01430}\\
\bottomrule
\end{tabular}
\end{table}

\paragraph{Approximation quality.}
GSRM yields the lowest overall mean and median grid RMSE (Table~\ref{tab:all}), improving mean RMSE over magnitude selection by $27.3\%$, geometry-only merging by $35.3\%$, and teacher greedy by $8.75\%$. It improves on teacher greedy in 38/60 individual configurations, with lower family--width mean error in four of six groups; greedy remains better for independently signed teachers at both widths. Teacher-instance cluster bootstrap over the 30 independently generated teachers (two widths retained within each cluster) gives a percentile 95\% interval of $[-.00281,-.00026]$ for mean (GSRM minus Greedy) RMSE. 

\paragraph{Computational cost and ablation.}
With single-threaded linear algebra, GSRM takes .03627 s versus .03634 s for greedy forward selection in the matched run: these should be regarded as comparable, not as evidence of a faster algorithm. Full least-squares candidate scoring takes .06300 s; shared-factorization scoring therefore reduces observed GSRM time by $42.4\%$ without changing the selected networks or RMSE. Geometry-only matching takes .00462 s, about $7.8\times$ faster than GSRM, at higher mean error. The simple magnitude and random-subset implementations are faster still (about .00031--.00041 s in a separate single-threaded run), illustrating the importance of presenting the accuracy--cost trade-off rather than claiming uniformly superior runtime. Timing comparisons across separate runs are descriptive and do not establish a matched-compute frontier.

\paragraph{What the theory certifies.}
Proposition~\ref{prop:overlap} provides a valid bound for a fixed collection of disjoint same-sign merges and ideal projection in a specified $L^2(\mu)$ space. The empirical GSRM algorithm instead updates coefficients and candidate pairs sequentially. Its training objective is evaluated exactly by least-squares projection, but the batch overlap theorem is not a direct population-risk certificate for the final sequential student.

\section{Discussion and conclusion}

We presented GSRM, a geometry-screened refit-aware compression framework that reduces ReLU network width by synthesizing new activation boundaries rather than merely removing existing neurons. The framework offers two complementary variants: geometry-only merging for computational efficiency and refit-aware merging for improved functional preservation. Across six evaluated methods, GSRM achieves the lowest aggregate approximation error with competitive compression time. The theoretical analysis provides an exact characterization of local merging distortion and an overlap-dependent error bound, establishing a mathematical foundation for geometry-guided structural reduction. These results demonstrate the effectiveness of combining activation-boundary geometry with reconstruction-aware selection for compressing shallow ReLU networks.

\end{document}